\documentclass[10pt,letterpaper,twocolumn]{article}
\usepackage[T1]{fontenc}
\usepackage{times,microtype,graphicx,booktabs,amsmath,amssymb}
\usepackage[letterpaper,top=0.80in,bottom=0.82in,left=0.86in,right=0.86in,headheight=13pt,headsep=14pt]{geometry}
\usepackage{natbib,tikz,caption,hyperref}
\makeatletter
\renewcommand\section{\@startsection{section}{1}{0pt}{-2.4ex plus -.5ex minus -.2ex}{.8ex plus .15ex}{\large\bfseries}}
\renewcommand\subsection{\@startsection{subsection}{2}{0pt}{-1.8ex plus -.4ex minus -.2ex}{.55ex plus .1ex}{\normalsize\bfseries}}
\renewcommand\paragraph{\@startsection{paragraph}{4}{0pt}{.65ex plus .2ex minus .1ex}{-.6em}{\normalsize\bfseries}}
\makeatother
\usepackage{float}
\definecolor{ink}{HTML}{143E5D}
\definecolor{ocean}{HTML}{006C70}
\definecolor{rust}{HTML}{A84221}
\definecolor{muted}{HTML}{425766}
\definecolor{pale}{HTML}{EAF3F4}
\definecolor{rulegray}{HTML}{CDD7DC}
\newcommand{\R}{\mathbb{R}}
\newcommand{\tr}{\operatorname{tr}}
\newcommand{\softmax}{\operatorname{softmax}}
\newcommand{\normdir}{\mathcal{N}}

\newcommand{\taskN}[1]{\ensuremath{N=#1}}

\newcommand{\na}{\textemdash}
\hypersetup{pdfauthor={Mohammed Mazin and Mishal Muneer},pdftitle={Meta-Learning Adaptations for Pretrained Language Models},colorlinks=true,linkcolor=ink,citecolor=ink,urlcolor=ink}
\newcommand{\appendixsetup}{\setlength{\intextsep}{8pt plus 1pt minus 1pt}\setlength{\parskip}{3pt plus 1pt minus 1pt}}
\begin{document}
\twocolumn[
\begin{center}
{\fontsize{17.5}{23}\selectfont\bfseries Meta-Learning Adaptations for Pretrained Language Models\par}
\vspace{7pt}
{\large Mohammed Mazin\hspace{2.7em}Mishal Muneer\par}
{TheWariend\par}
\vspace{5pt}
\end{center}
]

\begin{abstract}
Can a language model learn a classification task from examples once and then classify new cases without reading those examples again? We train the Experience Updater, a 7.9-million-parameter network that predicts how each example should change one layer of a frozen language model. Ridge regression combines these predictions into a single update. With 32 examples per task, the updated model reaches 74.9\% accuracy across 53 public tasks, a gain of 4.7 percentage points over prompting (95\% interval 0.8 to 8.7). A linear classifier on features from the same layer reaches 77.8\%, although it loses more accuracy when we corrupt the labels. On a private expense classification task, the default update reduces accuracy in two time periods, showing the risk of using one strength for every task.
\end{abstract}
\section{Introduction}

Suppose a team has routed 32 support tickets and wants help with the next thousand. The past tickets tell us which team handles a billing dispute, even when the written policy is silent. A language model can read those examples in its prompt. It can also reuse a cached prompt, learn a classifier on its hidden states, or change its weights. All four strategies can use the same labels. Where should the information go?

We study an update to one internal weight matrix. For each labeled example, a small network predicts how to change the output of a layer in the language model. A ridge regression combines these predictions into one matrix for the task. The network learns from other tasks, where it receives feedback on how well the updated model classifies \emph{new} examples. At deployment, the model needs only the task instructions, the answer choices and the new case.

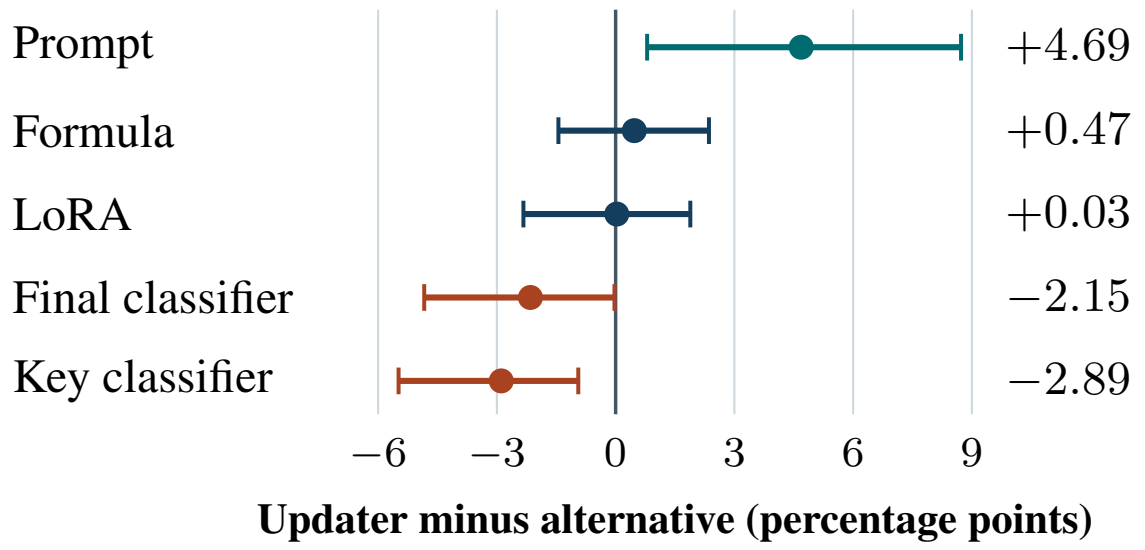
\begin{figure}[ht]
\centering
\begin{tikzpicture}[x=7.45pt,y=15.7pt,font=\small]
\foreach \x in {-6,-3,3,6,9}{
  \draw[rulegray,thin] (\x,0.6)--(\x,5.45);
}
\draw[muted,line width=.65pt] (0,0.6)--(0,5.45);
\foreach \x in {-6,-3,0,3,6,9}{
  \node[anchor=north,font=\footnotesize] at (\x,0.53) {$\x$};
}
\foreach \y/\lab/\lo/\m/\hi/\val/\col in {
  5/Prompt/0.796/4.688/8.726/{+4.69}/ocean,
  4/Formula/-1.445/0.472/2.358/{+0.47}/ink,
  3/LoRA/-2.329/0.029/1.887/{+0.03}/ink,
  2/Final classifier/-4.835/-2.152/-.029/{-2.15}/rust,
  1/Key classifier/-5.483/-2.889/-.943/{-2.89}/rust}{
\node[anchor=west] at (-15.7,\y) {\lab};
\draw[\col,line width=1.15pt] (\lo,\y)--(\hi,\y);
\draw[\col,line width=.75pt] (\lo,\y-.16)--(\lo,\y+.16) (\hi,\y-.16)--(\hi,\y+.16);
\fill[\col] (\m,\y) circle[radius=2.35pt];
\node[anchor=east] at (13.5,\y) {$\val$};}
\node[font=\footnotesize\bfseries] at (1.5,-.7) {Updater minus alternative (percentage points)};
\end{tikzpicture}
\caption{Accuracy differences on 53 public tasks with 32 examples each. Positive values favor the updater. Bars show paired 95\% bootstrap intervals. Both classifiers use a covariance transform. The key classifier reads the inputs to the projection that the updater edits. Its comparison is exploratory.}
\label{fig:forest}
\end{figure}

How much of the gain comes from changing an internal layer? On 53 public tasks, the updater beats prompting on 30, ties on four and loses on 19. Its mean accuracy is close to that of low-rank fine-tuning at the same layer. But a classifier that reads the same features used to construct the update wins on 31 tasks and loses on 12 (Figure~\ref{fig:forest}). A model can carry much of the information needed to learn the decision rule before any internal weights change.

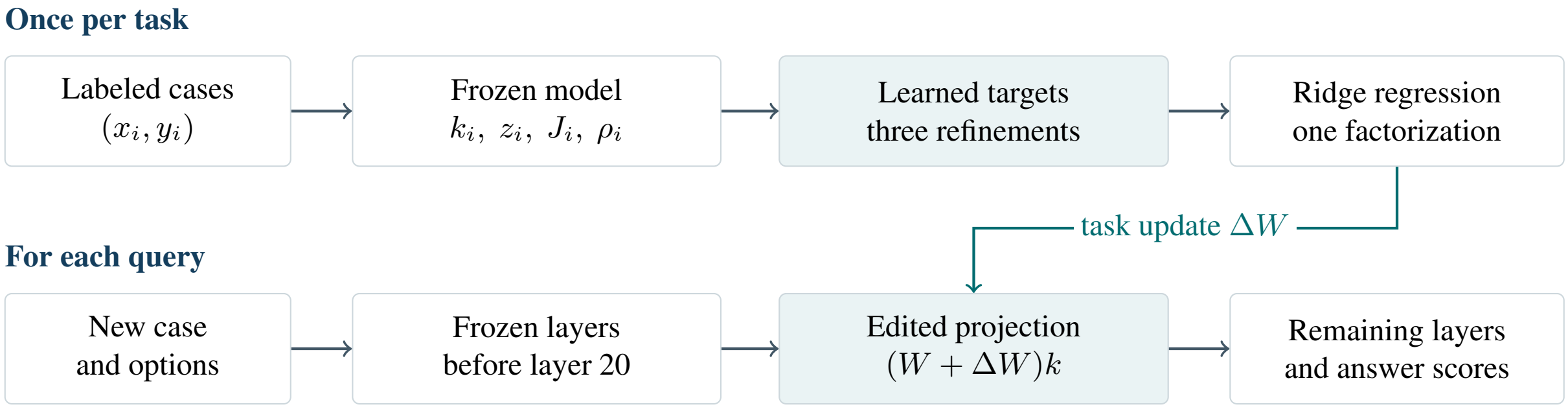
\begin{figure*}[t]
\centering
\begin{tikzpicture}[x=1pt,y=1pt,font=\small,
 stage/.style={draw=rulegray,rounded corners=2pt,minimum height=32pt,align=center,inner sep=2.5pt},
 edge/.style={->,draw=muted,thick}]
\node[font=\small\bfseries,text=ink,anchor=west] at (-5,67) {Once per task};
\node[font=\small\bfseries,text=ink,anchor=west] at (-5,-2) {For each query};
\node[stage,minimum width=83pt] (support) at (40,41) {Labeled cases\\$(x_i,y_i)$};
\node[stage,minimum width=107pt] (read) at (153,41) {Frozen model\\$k_i,\ z_i,\ J_i,\ \rho_i$};
\node[stage,fill=pale,minimum width=113pt] (learn) at (280,41) {Learned targets\\three refinements};
\node[stage,minimum width=97pt] (ridge) at (403,41) {Ridge regression\\one factorization};
\node[stage,minimum width=83pt] (query) at (40,-28) {New case\\and options};
\node[stage,minimum width=107pt] (lower) at (153,-28) {Frozen layers\\before layer 20};
\node[stage,fill=pale,minimum width=113pt] (edit) at (280,-28) {Edited projection\\$(W+\Delta W)k$};
\node[stage,minimum width=97pt] (upper) at (403,-28) {Remaining layers\\and answer scores};
\draw[edge] (support)--(read);
\draw[edge] (read)--(learn);
\draw[edge] (learn)--(ridge);
\draw[edge] (query)--(lower);
\draw[edge] (lower)--(edit);
\draw[edge] (edit)--(upper);
\draw[edge,draw=ocean] (ridge.south)--(403,7)--node[midway,fill=white,inner sep=2pt,text=ocean]{task update $\Delta W$} (280,7)--(edit.north);
\end{tikzpicture}
\caption{Support examples determine a single reusable update. The model computes answer derivatives during setup. A query uses the resulting matrix without retrieving support cases or recomputing derivatives. Training uses the query labels to improve the target predictor.}
\label{fig:system}
\end{figure*}

We therefore use two comparisons throughout the paper. Prompting measures what the model can learn from the examples in context. A linear classifier asks how much of the same signal is already present in its features.

When does the learned update earn its extra cost? We compare it with a formula that uses the same ridge solver, vary the number of examples and deliberately corrupt some labels. The learned update gains most over the formula on tasks governed by hidden rules. With noisy labels, the advantage of a linear classifier on the public tasks shrinks.

How should we decide whether to apply an update? On one company's expense records, the base model already performs well. An update strength selected on public validation tasks reduces its accuracy by 18.5 points with 32 examples. A smaller strength helps on those decisions, but the same setting fails in an earlier period. We report both tests and a third test on two support tasks, including the cases in which a rule for withholding updates fails.

\section{Learning the Update}
\label{sec:method}

\subsection{One matrix per task}

A task has $C$ allowed answers and a support set $S=\{(x_i,y_i)\}_{i=1}^N$ of past decisions. A separate set of queries measures how well the model classifies new cases. Figure~\ref{fig:system} separates setup from prediction. Each $x_i$ includes the case, the instructions and the options. The model produces one score per option. We take the option with the highest score.

Our base model is Resolve-4B, a Qwen3.5-4B model trained with the JevK5 decision-model recipe \citep{qwen,jev}. We freeze the checkpoint and add a removable matrix $\Delta W$ to the feed-forward output projection $W$ in decoder layer 20. At every token position, this replaces $Wk$ by
\begin{equation}
 Wk + \Delta W k .
 \label{eq:apply}
\end{equation}
Here $k\in\R^{p}$ is the input to the projection, $p=9{,}216$ and the output dimension is $d=2{,}560$. Switching tasks means switching matrices. Removing the update returns the original model.

\subsection{What should change for one example?}

Consider a ticket that should go to billing. We want to raise the billing score relative to the alternatives. Which directions in the layer output would do that? We record four quantities at the answer position of each support example.
\begin{itemize}
\item The \emph{key} $k_i$ is the input to the projection.
\item The vector $z_i$ contains the $C$ answer scores.
\item The scalar $\rho_i$ is the root mean square of $Wk_i$.
\item Row $j$ of $J_i\in\R^{C\times d}$ is the derivative of score $j$ with respect to $Wk_i$ at that position.
\end{itemize}
A small change $r_i$ to the output shifts the scores by approximately $J_i r_i$. A simple rule could move along the gradient of the correct answer's log probability. We train a network to choose the direction and magnitude that work well on other cases from this task.

Our network assigns a weight to each row of $J_i$ using the answer probability, an indicator for the given label and four other scalars. It normalizes the weighted sum to a direction $a_i$. A second network sees both $a_i$ and the average direction across the support set. It predicts a correction, so examples can influence each other's targets even before the regression. Appendix~\ref{app:training} gives the exact inputs and architecture.

\subsection{How should examples interact?}

The same matrix must work for every example. Let $K$ and $R$ contain rows $k_i^\top$ and $r_i^\top$. With untransformed keys, the ridge problem is
\begin{equation}
 \min_D\ \lVert K D^\top-R\rVert_F^2+\eta\lVert D\rVert_F^2 .
 \label{eq:ridge}
\end{equation}
For intuition, consider two identical keys whose targets disagree. The matrix must give them the same output. The squared loss pulls that output toward the mean of their targets, and the penalty shrinks it toward zero.

The choice of similarity between keys matters. Suppose two billing tickets describe different products. If the product varies widely among cases with the same answer, that variation may distract the regression. We downweight directions with high within-class variance across training tasks. With covariance $\Sigma=V\Lambda V^\top$ and mean eigenvalue $\bar\lambda$, the transform is
\begin{equation}
 L=(\Lambda/\bar\lambda+gI)^{-1/2}V^\top,\quad M=L^\top L .
 \label{eq:map}
\end{equation}
We solve Equation~\ref{eq:ridge} with transformed keys $KL^\top$ and fold $L$ into the resulting matrix. Writing $H=KMK^\top$ gives
\begin{align}
 \eta &= \exp\!\big(\ell+c\log(N/32)\big)\,\tr(H)/N,\\
 A &=(H+\eta I)^{-1}KM,\qquad D=R^\top A .
 \label{eq:solution}
\end{align}
The network learns $\ell$ and $c$. We train it with $M=I$, then estimate the transform from training tasks and choose $g=3$ on validation tasks. The model needs no separate transform when it processes a query.

\subsection{Three refinements, one factorization}

The network predicts three successive corrections. We factor $H+\eta I$ once by double-precision Cholesky decomposition. Starting at $D_0=0$, step $t$ uses
\begin{align}
 z_i^{(t)} &= z_i + J_i D_{t-1}k_i,\label{eq:scores}\\
 D_t &= D_{t-1}+\alpha R_t^\top A,\quad t=1,2,3 .
 \label{eq:step}
\end{align}
Here $R_t$ stacks the targets computed from the current scores and $\alpha$ controls update strength. We set $\Delta W=D_3$. Because $\alpha$ enters every step, it also influences later targets. Varying it can change the direction of the final update as well as its size.

Only the intermediate support scores use a linear approximation. We evaluate queries with the actual updated model at every position. Constructing the update requires a forward computation and one backward pass per answer to obtain the Jacobians. There are no task-specific optimizer steps.

\subsection{What a query retrieves}

The update has a useful interpretation. Define $R_*=\alpha\sum_{t=1}^3 R_t$. At any query position, the extra output equals
\begin{equation}
 \Delta W k = R_*^\top (H+\eta I)^{-1}KMk .
 \label{eq:query}
\end{equation}
The vector $KMk$ measures similarity to each support example. The inverse accounts for similarities among the examples themselves. The resulting coefficients mix their target vectors, which then pass through the remaining nonlinear layers. This motivates a direct control. We can feed the same key to a classifier and correct the answer scores directly.

Equation~\ref{eq:query} also shows that the rank of the update is at most $N$. Our implementation stores the dense matrix. Keeping $R_*^\top$ and $A$ as factors would take $4N(d+p)$ bytes in single precision, or 1.51 MB at $N=32$. This is a storage calculation. We did not benchmark factored inference.

\subsection{Training across tasks}

An episode samples a task, a support set and disjoint queries. The updater constructs $\Delta W$ using only the support set. We minimize query cross-entropy by differentiating through the model above the edited projection and through the solve. The intermediate score estimates in Equation~\ref{eq:scores} are detached during training. The 7.9 million trainable parameters belong to the updater. We check that the base weights remain unchanged.

The final training stage uses 397 tasks with 148,622 examples. These include 138 Super-NaturalInstructions tasks \citep{sni}, 199 tasks from the base model's post-training corpus with renamed answers, and 60 generated rule tasks. We sample 8 to 1,024 support examples. In 35\% of episodes, we replace a random 5--30\% of their labels with incorrect ones. Query labels stay clean. Appendix~\ref{app:training} details the earlier stages and training schedule.
\section{Experimental Design}
\label{sec:design}

We compare methods on the same support examples and queries. Each task contributes 64 test queries. We first evaluate on public text classification tasks, then vary the decision rule and support size in controlled tasks. Section~\ref{sec:company} examines a separate source of variation, the time period from which decisions are drawn.

\paragraph{Public tasks.}
Of the 53 public tasks, 46 come from Super-NaturalInstructions and seven come from other datasets. For example, the model may have to recognize spam or decide whether a passage answers a question. Thirty-nine tasks have two options and the rest have three to five. We use 32 support examples for the primary comparison.

\paragraph{Coded labels.}
For 27 of these tasks we randomly permute the labels, call them Category A, Category B and so on, and replace the original instructions with a generic categorization request. This tests whether the model can infer a local convention. Both the instructions and the answer names change. These are variants of the public tasks, so we report them separately.

\paragraph{Hidden rules.}
We use 12 tasks with hand-written rules and 12 with generated rules. The model sees the inputs and decisions but never the rules. For example, a refund rule may depend on several properties of an order. We test $N\in\{8,32,128\}$. Six more generated tasks allow up to 1,024 examples. Training and evaluation use different generator seeds.

\subsection{What each alternative learns}

\paragraph{Prompting.}
We list all support cases and their correct decisions before the query, following the few-shot approach of \citet{brown}. We also retrieve 4, 8 or 16 of the 32 examples by similarity to the query \citep{retrieval}. We time a cached prefix separately.

\paragraph{Fine-tuning.}
Each task gets its own LoRA adapter \citep{lora} on the same projection as the updater. Validation selects rank 8, a learning rate of 0.003 and 40 passes over the support set. The best validation score occurs at the largest number of passes tested. Longer training and adapters on multiple layers remain open comparisons.

\paragraph{Formula.}
To test what the network adds, we replace its predictions with a weighted combination of two directions. One increases the correct label's log probability. The other increases its score relative to the mean score. The formula uses raw keys and a strength chosen on a split of the support set. We separately compare methods at fixed strength to remove this difference.

\paragraph{Linear classifiers.}
We fit regularized multinomial logistic regression to the last hidden state. The classifier adds a linear correction to the frozen model's scores (\emph{linear + scores}). The \emph{final classifier} first transforms those hidden states using within-class covariance. A third variant, the \emph{key classifier}, uses the same input $k$ as the edited projection and adds its correction directly to the answer scores. This lets us ask how useful the keys are without sending an update through the remaining layers.

The two transformed classifiers estimate covariance from validation data, leaving out the task being scored during validation. The updater estimates it from training data. Thus the key classifier shares the updater's input features, while the metric and fitting objective differ. Appendix~\ref{app:protocol} gives the regularization grids and preprocessing details.

\subsection{Selection and uncertainty}

We select settings at \taskN{32} on 16 generated validation tasks and a separate group of 22 public tasks with 11 coded variants. We average the two group means with equal weight. The updater's default strength is $\alpha=1$. The test tasks are held out from updater training. Previous development evaluations used the same test suites, so we treat the results as benchmark estimates.

We average accuracy equally over tasks. For each difference, we resample paired task scores 10,000 times and report the 2.5th and 97.5th percentiles. All differences use unrounded scores and are in percentage points. An interval spanning zero leaves the direction unresolved. We did not test equivalence. Intervals are unadjusted for multiple comparisons and do not include variation across training runs or new support draws.

We distinguish the original comparisons from three exploratory analyses of the saved task scores. These analyses compare the updater with the key classifier, separate the formula from the covariance transform at fixed strength, and measure how the gap between methods changes under label noise. No additional model training enters these analyses.

\section{What Explains the Accuracy Gains?}
\label{sec:evidence}

\begin{table}[t]
\caption{Mean accuracy (\%) with 32 examples. Public and coded tasks overlap. Written and Gen.\ denote the two hidden-rule suites. The last two classifiers use transformed features.}
\label{tab:main}
\centering\small
\setlength{\tabcolsep}{3.4pt}
\begin{tabular}{@{}lrrrr@{}}
\toprule
Method & Public & Coded & Written & Gen. \\
\midrule
Frozen model & 66.1 & 44.7 & 40.8 & 39.5 \\
Prompt & 70.3 & 63.3 & 77.2 & 66.9 \\
LoRA & 74.9 & 70.3 & 75.0 & 63.3 \\
Formula & 74.5 & 68.6 & 70.6 & 51.6 \\
\midrule
Linear + scores & 76.2 & 70.4 & 80.5 & 65.1 \\
Final classifier & 77.1 & 71.5 & 82.3 & 67.3 \\
Key classifier & 77.8 & 72.2 & 84.9 & 65.5 \\
\midrule
Updater & 74.9 & 70.8 & 80.7 & 64.8 \\
\bottomrule
\end{tabular}
\end{table}

\subsection{The comparison changes with the baseline}

On the public tasks, prompting raises accuracy from 66.1\% to 70.3\%. The updater reaches 74.9\% (Table~\ref{tab:main}). Its paired gain over prompting is 4.69 points, with a 95\% interval of $[0.80,8.73]$. The median task gains 3.125 points. Individual changes range from a 45.3-point loss to a 51.6-point gain. The average hides substantial variation in which method works best.

On the coded variants, the frozen model reaches only 44.7\%. The updater improves on prompting by 7.47 points $[3.70,11.52]$. Retrieving fewer examples saves tokens but yields no higher mean accuracy than presenting all 32 in either suite (Appendix~\ref{app:costs}).

The comparison with LoRA is much closer. On the public tasks the two methods differ by one correct answer in 3,392 queries, a mean gap of 0.03 points $[-2.33,1.89]$. The updater's advantage over the formula is also small and uncertain at 0.47 points $[-1.44,2.36]$.

A linear classifier is a stronger alternative. Adding a linear correction to the final scores gives 76.2\%. Transforming the features first gives 77.1\%. The key classifier reaches 77.8\%, putting the updater 2.89 points behind $[-5.48,-0.94]$. The key classifier also has the highest mean on coded tasks, though the interval for that comparison spans zero. These results limit what we can infer from the improvement over prompting. The same features support a competitive decision rule without changing the model internally.

\subsection{Learning the targets helps on hidden rules}

\begin{table}[t]
\caption{Accuracy (\%) as the support set grows. Key denotes the classifier on the edited projection's inputs. LoRA was evaluated with 32 and 128 examples.}
\label{tab:rules}
\centering\small
\setlength{\tabcolsep}{3.7pt}
\begin{tabular}{@{}lrrrrr@{}}
\toprule
Rules & $N$ & Prompt & LoRA & Key & Updater \\
\midrule
Written & 8 & 67.2 & \na & 62.5 & 55.7 \\
 & 32 & 77.2 & 75.0 & 84.9 & 80.7 \\
 & 128 & 85.8 & 95.6 & 96.1 & 93.8 \\
\addlinespace
Generated & 8 & 51.6 & \na & 45.3 & 46.7 \\
 & 32 & 66.9 & 63.3 & 65.5 & 64.8 \\
 & 128 & 70.3 & 95.7 & 85.5 & 84.8 \\
\bottomrule
\end{tabular}
\end{table}

With eight examples, prompting leads the updater by 11.5 points on hand-written rules and 4.9 on generated rules. By 128 examples, the updater leads prompting on both suites (Table~\ref{tab:rules}). LoRA reaches 95.7\% on generated rules at that size, 10.9 points ahead of the updater.

What accounts for the gain over the formula? We set $\alpha=1$ for both methods and remove the covariance transform. This holds the key representation and update strength fixed while allowing the target rule and ridge parameters to differ. On public tasks with 32 examples, the learned update gains only 0.97 points $[-0.68,2.56]$. On generated rules with 128 examples it gains 16.93 points $[8.33,26.69]$. Restoring the transform adds another 3.65 points on those rules, compared with $-0.21$ on public tasks (Appendix~\ref{app:controls}).

On the six long tasks, the updater rises from 56.0\% with 32 examples to 95.1\% with 1,024. The formula with automatic strength falls from 82.0\% at 512 to 71.1\% at 1,024. The final classifier reaches 97.4\% at 1,024. The long tasks show that the update can absorb more examples. They provide little evidence about long histories of natural text, and we have no prompt results on these six tasks.

\subsection{Which method loses less under label noise?}

\begin{figure}[t]
\centering
\begin{tikzpicture}[x=56pt,y=9pt,font=\small]
\foreach \y in {68,70,72,74,76,78}{
\draw[rulegray] (0,\y)--(2.05,\y);
\node[anchor=east] at (-.04,\y) {\y};}
\node[anchor=west,font=\footnotesize\bfseries] at (-.3,79.65) {Accuracy (\%)};
\foreach \x/\label in {0/0,1/3,2/6}{
\node[anchor=north] at (\x,67.8) {\label};}
\node[font=\footnotesize] at (1,65.35) {Incorrect support labels (out of 32)};
\draw[rust,thick,dashed] (0,77.830)--(1,75.531)--(2,71.610);
\draw[ocean,line width=1.3pt] (0,74.941)--(1,73.408)--(2,72.700);
\draw[ink,thick,densely dotted] (0,70.254)--(1,69.192)--(2,68.986);
\foreach \x/\a/\b/\c in {0/77.830/74.941/70.254,1/75.531/73.408/69.192,2/71.610/72.700/68.986}{
\fill[rust] (\x,\a) ++(-2pt,-2pt) rectangle ++(4pt,4pt);
\fill[ocean] (\x,\b) circle[radius=2.3pt];
\draw[ink,thick,fill=white] (\x,\c) circle[radius=2pt];}
\draw[ocean] (2.06,72.7)--(2.19,73.25);
\draw[rust] (2.06,71.61)--(2.19,71.05);
\node[text=ocean,anchor=west] at (2.18,73.25) {Updater};
\node[text=rust,anchor=west] at (2.18,71.05) {Key classifier};
\node[text=ink,anchor=west] at (2.18,68.99) {Prompt};
\end{tikzpicture}
\caption{Public tasks with 32 examples. We change zero, three or six support labels and keep all queries clean. The updater loses fewer points than the key classifier. At six changes, the paired interval for the gap still includes zero.}
\label{fig:noise}
\end{figure}
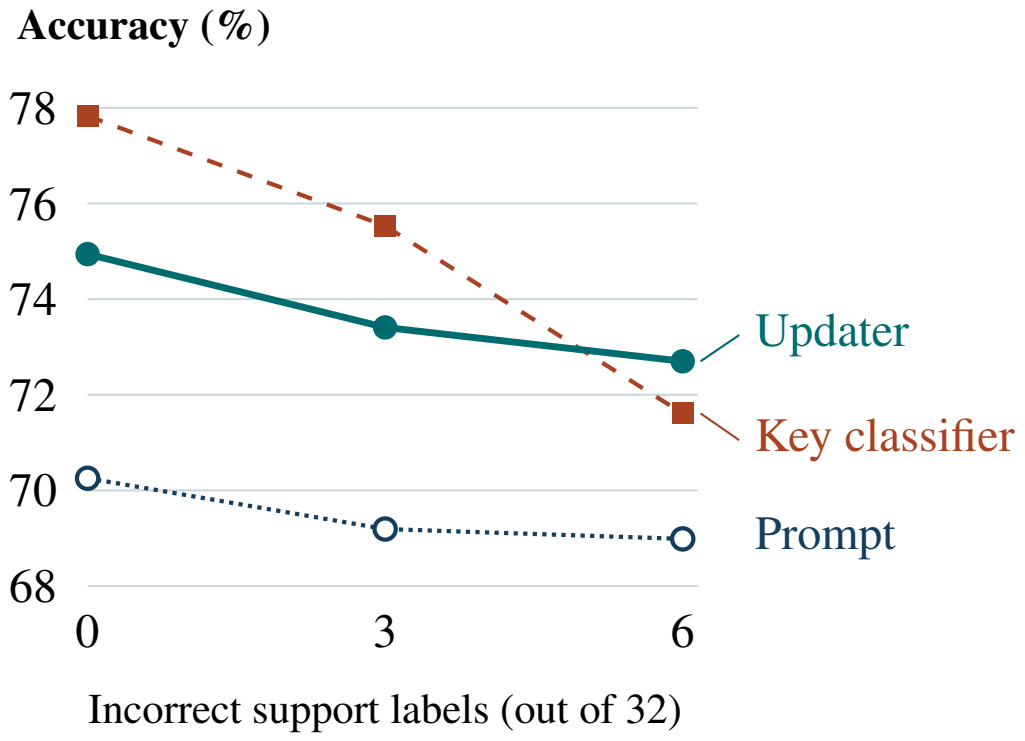

We replace a uniformly selected subset of the support labels with a different allowed answer, using the same corruptions for each method. We round the target number of errors to the nearest integer, so 20\% noise means six changes at \taskN{32}. Figure~\ref{fig:noise} shows the result on public tasks.

The key classifier loses 6.22 points, compared with 2.24 for the updater. To compare those losses directly, we calculate the updater's lead over the key classifier on each task and subtract its clean-label lead from its noisy-label lead. This change averages $+3.98$ points $[1.98,5.90]$. The noisy-label accuracies themselves differ by just $+1.09$ points $[-1.74,3.51]$. Thus we can distinguish the drops more clearly than the final accuracies.

The pattern varies across suites. With 20\% noise and 128 examples, the updater leads the key classifier by 5.21 points on written rules and 2.34 on generated rules. On coded tasks at \taskN{32}, it trails by 2.08 points. The updater saw label noise during training. We lack a matched training run without it, so the source of the smaller drop remains uncertain.

\subsection{Cost depends on what can be reused}

In a batch-one timing study on six public tasks, a warm prompt cache takes 2.0 seconds to build and 179 milliseconds per query. An earlier updater without the covariance transform takes about 14 seconds to set up and 197 milliseconds per query. The cache also reuses instructions that the updated model reads on every query. Under this setup, increasing the number of queries cannot recover the extra setup time.

The dense update occupies 94 MB per task, compared with 141 MB for the prefix cache in this measurement. A linear head is much smaller. For five answers, a dense correction on the keys needs roughly 0.18 MB in single precision, excluding shared preprocessing. The updater also uses a shared covariance transform and a shared network.

The selected LoRA run takes about 202 seconds per public task including feature preparation. This comparison uses separate measurements and different task coverage. It suggests a setup advantage over the tested 40-pass schedule. A direct timing study of the final updater and the classifiers is still needed (Appendix~\ref{app:costs}).
\section{Does the Update Transfer Across Time?}
\label{sec:company}

We study three private classification tasks from one company. Two assign a support ticket to an agent or a unit. The third selects the account for an expense. The newest test period contains three observed answers for each support task and ten for expenses. Historical decisions serve as labels. The evaluation measures agreement with those decisions, which may themselves contain errors.

For each task, a window contains 1,000 past decisions followed by 400 test decisions. Each support set takes the most recent $N$ decisions from the history, with $N\in\{8,32,128,512,1000\}$. We evaluate windows in reverse chronological order, starting with the newest (A). Within every window, the support data always precede the test data. Windows within a task share no records. Wording can recur.

We use written decision rules fixed before evaluating each new window. After inspecting a window, we use it only for diagnosis or to motivate the next test. Intervals here resample the 400 paired test decisions, so they describe uncertainty within a period. They cannot capture future changes in the task. Appendix~\ref{app:private} gives all results.

\subsection{A default that fails twice}

\paragraph{Window A.}
With 32 examples, the base model correctly assigns 310 of 400 expenses. The prompt raises this count to 348. The updater at the default strength reduces it to 236. Every history size yields an accuracy below the base model's 77.5\%. At 1,000 examples the prompt reaches 97.0\%, a linear classifier reaches 95.2\%, and the updater reaches 65.2\%. The history clearly contains useful information.

A diagnostic sweep suggests a simple fix. With 1,000 examples, reducing $\alpha$ from 1 to 0.4 raises accuracy to 91.8\%. But we noticed this improvement only after examining the test answers. We therefore evaluated a rule for picking strength on an earlier window.

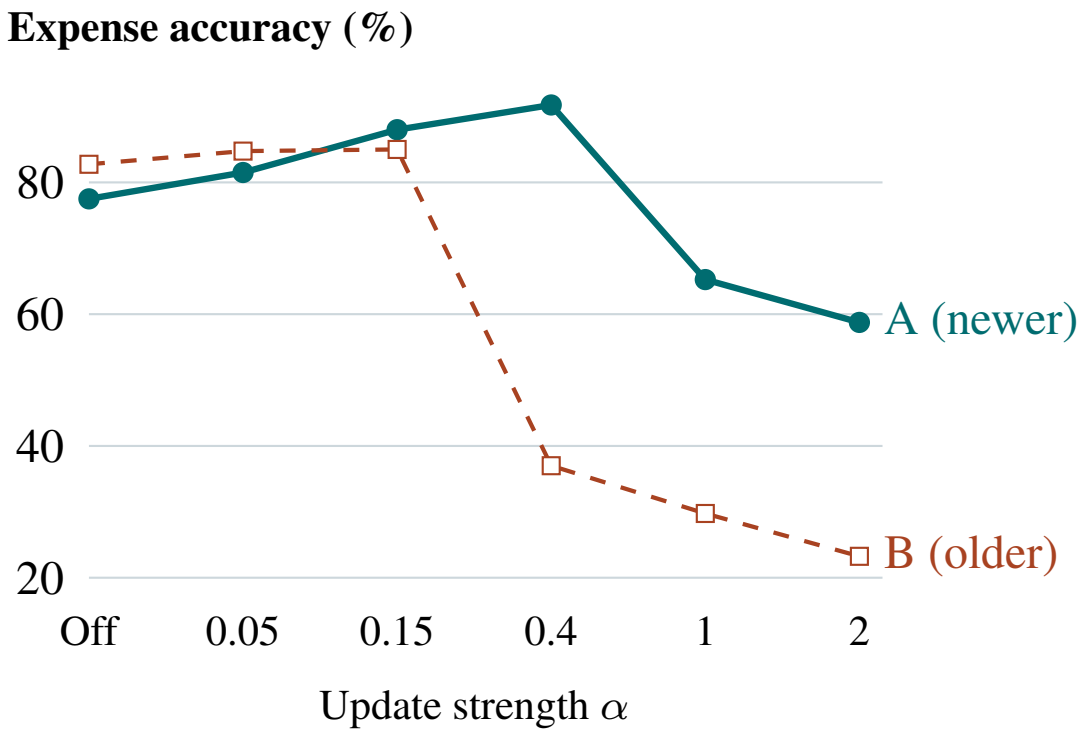
\begin{figure}[t]
\centering
\begin{tikzpicture}[x=29pt,y=1.24pt,font=\small]
\node[anchor=west,font=\footnotesize\bfseries] at (-.65,103) {Expense accuracy (\%)};
\foreach \y in {20,40,60,80}{
\draw[rulegray] (0,\y)--(5.15,\y);
\node[anchor=east] at (-.04,\y) {\y};}
\foreach \x/\lab in {0/Off,1/0.05,2/0.15,3/0.4,4/1,5/2}{
\node[anchor=north,font=\footnotesize] at (\x,17) {\lab};}
\node[font=\footnotesize] at (2.5,0) {Update strength $\alpha$};
\draw[ocean,line width=1.2pt] (0,77.5)--(1,81.5)--(2,88)--(3,91.75)--(4,65.25)--(5,58.75);
\draw[rust,thick,dashed] (0,82.75)--(1,84.75)--(2,85)--(3,37)--(4,29.75)--(5,23.25);
\foreach \x/\a/\b in {0/77.5/82.75,1/81.5/84.75,2/88/85,3/91.75/37,4/65.25/29.75,5/58.75/23.25}{
\fill[ocean] (\x,\a) circle[radius=2pt];
\draw[rust,fill=white] (\x,\b) ++(-1.6pt,-1.6pt) rectangle ++(3.2pt,3.2pt);}
\node[text=ocean,anchor=west] at (5.04,58.75) {A (newer)};
\node[text=rust,anchor=west] at (5.04,23.25) {B (older)};
\end{tikzpicture}
\caption{The same strength can help in one period and hurt in another. With 1,000 past expenses, $\alpha=0.4$ improves accuracy by 14.25 points in A and lowers it by 45.75 in B. The sweep is retrospective. Horizontal positions mark the discrete settings tried.}
\label{fig:periods}
\end{figure}

\paragraph{Window B.}
Before testing the preceding 1,400 records, we chose the smallest strength whose paired validation interval against the best setting included zero. The rule again chose 1. At 32 examples, accuracy fell from 82.8\% to 33.2\%, a drop of 49.5 points $[44.0,55.0]$. At 1,000 examples, even the apparently attractive setting of 0.4 would have scored just 37.0\% (Figure~\ref{fig:periods}).

The written criterion required the interval for the difference from the base model to extend to zero or higher. Eight of 15 task and history combinations met it. All five expense comparisons failed, as did support-unit assignment with 8 and 32 examples. A wide interval can meet this criterion even when the point estimate is negative.

\subsection{Can the task's own history tell us when to update?}

\paragraph{Window C.}
Only the support tasks had enough earlier data for a third disjoint window. With 8 or 32 examples, we used a strength selected on validation tasks with coded answers. With at least 128, we reserved the most recent 64 examples to compare five strengths against leaving the model unchanged. We applied the best candidate only when its paired interval on those 64 examples lay above zero. The same 64 examples served for selection and screening, which can make that interval optimistic.

The rule withheld the update in five of six long-history comparisons. This avoided losses in those five cases by construction, but it also missed an improvement. With 512 examples, the default update reached 55.5\% on agent assignment while the rule retained the base score of 47.2\%. With eight examples, the rule applied the update to unit assignment. The difference from the base model was $-18.5$ points $[-23.0,-14.0]$.

The rule failed all three prespecified requirements. Only nine of ten intervals reached zero or higher. The worst lower endpoint was $-23.0$ points, below the required $-3.125$. The mean difference was $-2.05$ points, with a one-sided 95\% lower bound of $-3.28$.

\paragraph{Revisiting expenses.}
There was no fresh third expense window. In a retrospective check on window B with 512 examples, the base model scored 40.6\% on the 64 screening decisions and 82.8\% on the next 400. The chosen update scored 71.9\% on the screen and 31.5\% on the test. A rule that relies on recent accuracy can fail precisely when the recent past poorly represents the next batch.

\section{Related Work}

\paragraph{Learning to edit weights.}
KnowledgeEditor and MEND learn to turn gradients into parameter edits \citep{editor,mend}. MEMIT solves for changes to feed-forward layers that store many associations \citep{memit}. The closest mathematical precedent is MALMEN \citep{malmen}, which learns a network for editing many facts and aggregates its predictions by least squares. Our contribution concerns what the network predicts and how it is trained. It combines answer-specific derivatives into output targets, revises them using the other examples in a task, and learns from classification loss on disjoint queries.

\paragraph{Predicting task parameters.}
HyperTuning generates prefixes or adapters from demonstrations \citep{hyper}. Text-to-LoRA uses task descriptions \citep{t2l}, and SHINE predicts low-rank adapters from context \citep{shine}. Our approach requires labeled choices and derivatives of their scores. In return, it allows the network to predict one output target per example and leaves the construction of a shared matrix to a differentiable solver. R2-D2 similarly trains through ridge regression for few-shot prediction \citep{r2d2}. Here the fitted matrix acts inside the language model.

\paragraph{Comparisons for few-shot learning.}
Prior work compares parameter-efficient tuning with in-context examples \citep{tfew}, and shared-prefix caching changes the cost of repeated prompts \citep{cache}. Linear probes assess what hidden states already encode \citep{probes}. We use them as operational alternatives with access to the same labeled decisions. The classifier on the projection input is especially useful for separating the quality of the representation from the value of an internal edit.

\section{Limitations and Conclusion}

The results concern one four-billion-parameter model and fixed answer sets. They leave open how the method behaves on free-form generation or on other model families. A separately trained layer-16 updater scored 68.8\% on public tasks, compared with 74.9\% for the final layer-20 system. The runs differ in training history, so we cannot attribute the gap to layer alone.

The task-specific matrix also needs careful routing. Applying each public task's update to a different task lowered mean accuracy by 12.4 points $[-17.6,-7.2]$. On the coded variants the estimate was $+1.5$ points $[-3.4,5.7]$. The private tests cover just one organization. They establish that large losses are possible and say little about how often such losses occur elsewhere.

For repeated classification with clean labels, the most informative first comparison is a classifier on the features the updater sees. It is cheaper to store and more accurate on our public tasks. The case for learning an internal update is strongest against a fixed update formula on hidden rules. Its smaller loss under label noise warrants a separate test with independently drawn histories. The open problem is to identify, before seeing the next answers, which tasks benefit from an update and which should keep the base model.
\section*{Impact Statement}

Adapting a model to local practice can reduce repetitive work. It can also reproduce past errors or unequal treatment. The expense results show how an update can make decisions substantially worse even when a rule performed well on validation tasks. In settings where errors affect people, a responsible evaluation would include error costs, subgroup performance, human review and a way to revert the update. We measured agreement with historical labels and did not assess those broader outcomes.

A weight update can encode sensitive information even when a prompt contains no previous cases. The private evaluation used anonymized inputs. We report aggregate results and withhold individual records. We make no claim of formal privacy protection.

\section*{AI Disclosure Statement}

The authors used Claude (Anthropic) and Codex (OpenAI) to assist with experimental code and manuscript preparation. Codex also assisted with substantial redrafting, checking references, preparing figures and tables, and analyzing saved task scores. The numerical checks included recomputing public-task averages and paired differences from per-task results and comparing them with the existing tables. The authors designed the research, directed the experiments and are responsible for the manuscript.

\clearpage
\onecolumn
\appendix
\ifdefined\appendixsetup\appendixsetup\fi
\newcommand{\apptab}[4]{%
\begin{table}[H]
\centering
\caption{#2}\label{tab:#1}
\small\setlength{\tabcolsep}{#3pt}
#4
\end{table}}
\section{Target Network and Training}
\label{app:training}

\subsection{From score derivatives to targets}

For each example $i$ and step $t$, let $p_i=\softmax(z_i^{(t)})$, $h=\log(N/32)$, and $J_{ij}$ be the $j$th row of $J_i$. The indicator $\delta_{j,y_i}$ is one for the observed label and zero otherwise. The same network $G_\theta$ scores every option. We recompute the direction $a_i$ and its task mean $\bar a$ at each step. With $\normdir(v)=v/(\lVert v\rVert_2+10^{-6})$, the computations are
\begin{align}
 w_{ij}&=G_\theta\!\left(p_{ij},\,\delta_{j,y_i},\,\log(p_{ij}+10^{-9}),\,\log C,\,\log\rho_i,\,h\right),\\
 a_i&=\normdir\!\left(\sum_{j=1}^{C} w_{ij}J_{ij}^\top\right),\qquad
 \bar a = \frac{1}{N}\sum_{i=1}^N a_i,\qquad u_i=(\log\rho_i,p_{i,y_i},\log C,h),\\
 r_i^{(t)}&=\rho_i\sqrt d\,\exp(s_t+b_t h)\left[a_i+ F_\theta(a_i,\bar a,u_i)\right].
\end{align}
The dimensions of $G_\theta$ are $6,64,64,1$. Those of $F_\theta$ are $2d+4,1024,d$. Both use GELU between linear layers. The two networks, three pairs of scale parameters $(s_t,b_t)$ and two ridge parameters $(\ell,c)$ have 7,876,681 trainable parameters in total. The output layer of the correction network starts at zero.

\subsection{Implementation of the solve}

For an example key $k$, the regressor uses $Lk$. The matrix mapping transformed keys to residuals is $R_*^\top(H+\eta I)^{-1}KL^\top$. Multiplying by $L$ on the right gives Equation~\ref{eq:solution} for the accumulated targets. We never form a $p$-dimensional normal equation for each task. The only task-specific factorization is $N$ by $N$. For intermediate predictions, the rows of $H(H+\eta I)^{-1}\alpha\sum_{j=1}^t R_j$ give the fitted changes at the support keys. Thus we can update support scores without materializing all three dense matrices.

To construct $L$, we center each training key on the mean of its task and answer class. For task $u$ with $n_u$ observations in $c_u$ observed classes and residual matrix $E_u$, the covariance contribution is $E_u^\top E_u/\max(1,n_u-c_u)$. We average across tasks with equal weight. A large eigenvalue reduces the corresponding direction's weight in Equation~\ref{eq:map}. The transform is shared across tasks.

\subsection{Training schedule}

The first stage used histories of 8 to 96 examples for 14,836 episodes over three hours. The second continued for 8,375 episodes over two hours and introduced long histories of up to 1,024 examples. We refer to the resulting checkpoint as the starting network. A third stage ran for three hours on two 16 GB T4 GPUs. It used 6,308 steps and four episodes per step, for 25,232 episodes. Four steps in stage two and five in stage three had nonfinite gradients in half precision and were skipped.

In the final stage, the support pools contained 133,486 examples and the disjoint query pools contained 15,136. Of 397 tasks, 76 supported long histories. Each episode sampled a history length in $(8,16,32,64,128,256,512,1024)$ with relative weights $(2,3,4,3,3,2,2,2)$. The probabilities of the instruction, post-training and generated task families were 0.4, 0.3 and 0.3. Within a family, we sampled a task eligible for the selected size and drew examples without replacement.

We used Adam with a peak learning rate of $3\times10^{-4}$, 200 warm-up steps, cosine decay to 3\% of the peak, gradient clipping at norm 1 and an exponential moving average with decay 0.998. The final stage used seed 7. An independent starting network and seed 11 gave a second run. An exploratory per-example ridge adjustment based on leave-one-out predictions was omitted after it hurt long histories with label noise in a linearized pilot.

\clearpage
\section{Data and Comparison Methods}
\label{app:protocol}

\subsection{Public data}

We use the following identifiers from Super-NaturalInstructions \citep{sni}. The 20 tasks in the first group also have coded variants.

\textbf{Original and coded.} 20, 50, 133, 1155, 1344, 1388, 1390, 1393, 1439, 1442, 1516, 1529, 1531, 1533, 1534, 1554, 1612, 1615, 1624 and 1640.

\textbf{Original only.} 190, 220, 226, 232, 233, 242, 290, 329, 349, 362, 391, 392, 623, 641, 642, 738, 827, 828, 879, 880, 890, 892, 935, 936, 937 and 970.

The other seven tasks also have coded variants. We use the test splits of SST-5 \citep{sst}, TweetEval emotion, hate and irony \citep{tweet}, and Poem Sentiment, the validation split of Twitter Financial News Sentiment, and the training split of SMS Spam. Split names identify the source pool. Support and test cases within each pool are distinct.

For instruction tasks, preprocessing retains up to eight labels with empirical frequency at least 3\%. This defines the answer inventory using the source corpus before sampling. We shuffle examples with a seeded random stream (2026), remove duplicate case strings and sample up to 152 cases per task. The input budget is 320 tokens for the base decision model. If needed, we shorten case text from 600 to 300 and then 150 characters, omitting cases that still exceed the budget. At least 128 cases must remain. Support examples come from the first 32 rows and queries from rows 65--128. Coded variants permute label assignments and use a generic instruction. Length filtering is applied to each variant.

We check for matching 200-character input prefixes between candidate text training tasks and validation or test data and exclude overlapping tasks. This cannot rule out semantic duplicates, shared source datasets or exposure during base-model training. The written rules use seed 777. Generated rule seeds are 11 and 31 in training, 12 in validation, 13 for the 12 test tasks and 23 for the six long tasks. Each standard rule task supplies a shuffled pool of 128 cases and 64 separate queries. Comparisons use the first support ordering, shared with the prompt baseline.

\subsection{Baselines and selection}

\paragraph{Prompting.}
We present each support case with the text of its correct option, then append the query and score the allowed answers. Retrieval ranks the 32 case texts by cosine similarity to the query using \href{https://huggingface.co/BAAI/bge-small-en-v1.5}{BGE-small-en-v1.5}. The closest case appears last.

\paragraph{Classifiers.}
We center features on the support mean and divide by the root mean squared centered norm. A constant feature supplies the intercept. We fit the coefficient matrix $B$ by L-BFGS, minimizing mean cross-entropy of $z_i+B^\top f_i$ plus $\lambda\lVert B\rVert_F^2/2$, where $f_i$ is the processed feature vector. The standalone classifier sets $z_i=0$. For the untransformed features, we try both the final hidden state and layer-20 keys with penalties $10^1,10^0,\ldots,10^{-6}$. Both select the final hidden state, with $10^{-3}$ for the standalone classifier and $10^{-4}$ for the additive classifier.

The transformed classifiers use validation examples centered within each task and class. The covariance excludes all variants of the target task for validation scoring. For test scoring it includes all validation tasks. We search $g\in\{30,3,0.3,0.03\}$ and the identity transform, with penalties $10^{-1},\ldots,10^{-6}$. Validation selects $(g,\lambda)=(0.03,10^{-6})$ for final states and $(0.3,10^{-5})$ for keys. The respective validation means are 70.0\% and 67.5\%. We retain the final-state comparison as the validation-selected result and label the key comparison exploratory.

\paragraph{LoRA.}
We train a fresh adapter on the layer-20 projection with Adam, cross-entropy and batches of eight. We test learning rates 0.001, 0.003 and 0.01 at rank 8 and 5, 10 and 20 passes, then extend the grid to 40 passes and test rank 16. The same validation criterion selects a configuration before test scoring.

\clearpage
\section{Task Accuracy and Paired Comparisons}
\label{app:public}

Each row aggregates the same 64 queries per task across all methods run in that setting. The 27 coded tasks also appear in the public suite. We never pool the two suites to obtain a larger sample. Dashes indicate missing measurements. In the following tables, \emph{Only} denotes a standalone linear classifier, \emph{Linear} adds a correction to the base scores, and \emph{Final} and \emph{Key} use transformed features. The table entries are percentages.

\apptab{allhist}{Mean accuracy by support size. Form.\ uses fixed target coefficients and an automatic strength. Refit learns ten scalars with the network correction disabled.}{4.3}{%
\begin{tabular}{@{}lrrrrrrrrrrr@{}}
\toprule
Suite & $N$ & Base & Prompt & LoRA & Form. & Refit & Only & Linear & Final & Key & Updater \\
\midrule
Public & 8 & 66.1 & \na & \na & 71.5 & 70.2 & 69.7 & 69.8 & 70.3 & 70.4 & 70.5 \\
 & 32 & 66.1 & 70.3 & 74.9 & 74.5 & 73.1 & 76.8 & 76.2 & 77.1 & 77.8 & 74.9 \\
\addlinespace
Coded & 8 & 44.7 & \na & \na & 59.3 & 59.4 & 62.3 & 62.0 & 62.6 & 63.4 & 61.9 \\
 & 32 & 44.7 & 63.3 & 70.3 & 68.6 & 66.7 & 70.5 & 70.4 & 71.5 & 72.2 & 70.8 \\
\addlinespace
Written & 8 & 40.8 & 67.2 & \na & 53.8 & 55.5 & 59.9 & 59.6 & 60.5 & 62.5 & 55.7 \\
 & 32 & 40.8 & 77.2 & 75.0 & 70.6 & 65.6 & 79.6 & 80.5 & 82.3 & 84.9 & 80.7 \\
 & 128 & 40.8 & 85.8 & 95.6 & 87.6 & 74.1 & 89.3 & 92.6 & 94.4 & 96.1 & 93.8 \\
\addlinespace
Generated & 8 & 39.5 & 51.6 & \na & 43.8 & 43.5 & 44.8 & 45.1 & 44.8 & 45.3 & 46.7 \\
 & 32 & 39.5 & 66.9 & 63.3 & 51.6 & 53.5 & 64.8 & 65.1 & 67.3 & 65.5 & 64.8 \\
 & 128 & 39.5 & 70.3 & 95.7 & 65.9 & 64.2 & 80.9 & 84.2 & 88.2 & 85.5 & 84.8 \\
\addlinespace
Long & 32 & 32.3 & \na & \na & 42.2 & 41.9 & 52.6 & 53.6 & 54.9 & 53.9 & 56.0 \\
 & 128 & 32.3 & \na & \na & 66.1 & 56.8 & 70.8 & 74.2 & 77.1 & 76.6 & 78.4 \\
 & 512 & 32.3 & \na & \na & 82.0 & 69.5 & 80.7 & 88.5 & 93.8 & 92.4 & 91.4 \\
 & 1{,}024 & 32.3 & \na & \na & 71.1 & 70.3 & 82.3 & 91.7 & 97.4 & 94.8 & 95.1 \\
\bottomrule
\end{tabular}%
}

\apptab{paired}{Updater minus each alternative at \taskN{32} in percentage points. Brackets give paired 95\% bootstrap intervals over tasks. The upper endpoint against the final classifier is close to zero.}{7}{%
\begin{tabular}{@{}lrr@{}}
\toprule
Alternative & Public (53) & Coded (27) \\
\midrule
Frozen model & $+8.81\,[4.78,\,13.36]$ & $+26.04\,[18.87,\,33.51]$ \\
Prompt & $+4.69\,[0.80,\,8.73]$ & $+7.47\,[3.70,\,11.52]$ \\
LoRA & $+0.03\,[-2.33,\,1.89]$ & $+0.46\,[-1.85,\,2.78]$ \\
Formula & $+0.47\,[-1.44,\,2.36]$ & $+2.20\,[-0.41,\,4.80]$ \\
Refit formula & $+1.80\,[-0.47,\,4.48]$ & $+4.11\,[1.33,\,7.06]$ \\
Linear only & $-1.89\,[-4.60,\,0.21]$ & $+0.23\,[-1.62,\,2.14]$ \\
Linear + scores & $-1.24\,[-3.92,\,0.83]$ & $+0.35\,[-1.62,\,2.37]$ \\
Final classifier & $-2.15\,[-4.83,\,-0.03]$ & $-0.69\,[-2.55,\,1.10]$ \\
Key classifier & $-2.89\,[-5.48,\,-0.94]$ & $-1.39\,[-3.18,\,0.23]$ \\
\bottomrule
\end{tabular}%
}

\apptab{rulepaired}{Updater minus each alternative on the two hidden-rule suites. Each suite contains 12 tasks. Columns identify the rule source and support size.}{3}{%
\begin{tabular}{@{}lrrrr@{}}
\toprule
Alternative & Written, 32 & Generated, 32 & Written, 128 & Generated, 128 \\
\midrule
Frozen model & $+39.97\,[31.25,\,47.79]$ & $+25.39\,[17.06,\,35.03]$ & $+52.99\,[45.18,\,59.90]$ & $+45.31\,[38.67,\,51.82]$ \\
Prompt & $+3.52\,[-1.56,\,9.11]$ & $-2.08\,[-11.20,\,6.90]$ & $+7.94\,[3.12,\,14.06]$ & $+14.45\,[11.07,\,17.97]$ \\
LoRA & $+5.73\,[-0.13,\,12.37]$ & $+1.56\,[-4.17,\,7.03]$ & $-1.82\,[-4.95,\,2.21]$ & $-10.94\,[-17.97,\,-4.30]$ \\
Formula & $+10.16\,[1.56,\,20.70]$ & $+13.28\,[4.95,\,22.79]$ & $+6.12\,[1.43,\,11.59]$ & $+18.88\,[10.81,\,28.39]$ \\
Refit formula & $+15.10\,[7.03,\,24.74]$ & $+11.33\,[5.99,\,18.75]$ & $+19.66\,[9.90,\,31.25]$ & $+20.57\,[13.93,\,28.52]$ \\
Linear only & $+1.17\,[-1.56,\,3.78]$ & $0.00\,[-4.56,\,4.95]$ & $+4.43\,[1.69,\,7.42]$ & $+3.91\,[0.13,\,7.42]$ \\
Linear + scores & $+0.26\,[-2.34,\,2.73]$ & $-0.26\,[-4.43,\,4.30]$ & $+1.17\,[-1.69,\,4.30]$ & $+0.52\,[-3.91,\,4.30]$ \\
Final classifier & $-1.56\,[-4.04,\,1.04]$ & $-2.47\,[-5.34,\,0.52]$ & $-0.65\,[-2.99,\,1.69]$ & $-3.39\,[-7.16,\,-0.78]$ \\
Key classifier & $-4.17\,[-7.03,\,-1.43]$ & $-0.65\,[-2.47,\,1.69]$ & $-2.34\,[-4.43,\,-0.52]$ & $-0.78\,[-2.47,\,1.17]$ \\
\bottomrule
\end{tabular}%
}

\clearpage
\section{How Target Choice and Label Noise Affect Results}
\label{app:controls}

\paragraph{Formula baseline.}
Let $e_y$ be the one-hot label vector. Two normalized directions are $v_i=\normdir(J_i^\top(e_{y_i}-p_i))$ and $m_i=\normdir(J_{i,y_i}^\top-C^{-1}\sum_{j=1}^C J_{ij}^\top)$. The baseline uses
\begin{equation}
 r_i^{(t)} = \rho_i\sqrt{d}\,\exp(s_t+b_t\log(N/32))\,(w_1v_i+w_2m_i).
\end{equation}
We use $w_1=0.98946$ and $w_2=0.00893$. The three step multipliers are 0.29490, 0.29372 and 0.29338. The relative ridge penalty is 0.001052. These values are rounded. The history slopes are zero. The refit version trains all ten scalar parameters for one hour using the final-stage episode distribution.

For automatic strength, we construct an update on the first half of the support set and score the next 64 examples or the entire remainder if smaller. We choose the most accurate $\alpha$ from $\{0.05,0.15,0.4,1,2\}$, preferring values closest to 1 in a tie, then reconstruct the update on the whole support set. The matched comparison below sets $\alpha=1$ for both methods.

\apptab{matched}{Exploratory decomposition. The first two accuracy columns use raw keys. The next two columns isolate the change from replacing the formula with the learned rule and then adding the transform. Intervals are paired over tasks.}{4.2}{%
\begin{tabular}{@{}lrrrrr@{}}
\toprule
Suite & $N$ & Fixed formula & No map & No map $-$ fixed formula & Updater $-$ no map \\
\midrule
Public & 32 & 74.2 & 75.1 & $+0.97\,[-0.68,\,2.56]$ & $-0.21\,[-1.00,\,0.59]$ \\
Coded & 32 & 69.6 & 70.7 & $+1.10\,[-1.16,\,3.41]$ & $+0.12\,[-1.10,\,1.39]$ \\
Written & 32 & 69.4 & 78.3 & $+8.85\,[-0.13,\,20.45]$ & $+2.47\,[0.00,\,5.60]$ \\
Generated & 32 & 50.7 & 62.9 & $+12.24\,[4.82,\,20.57]$ & $+1.95\,[-0.39,\,4.43]$ \\
Written & 128 & 84.1 & 91.5 & $+7.42\,[2.21,\,13.02]$ & $+2.21\,[0.65,\,3.91]$ \\
Generated & 128 & 64.2 & 81.1 & $+16.93\,[8.33,\,26.69]$ & $+3.65\,[2.47,\,4.82]$ \\
Long & 1{,}024 & 64.6 & 91.1 & $+26.56\,[18.75,\,36.20]$ & $+3.91\,[0.78,\,7.55]$ \\
\bottomrule
\end{tabular}%
}

\apptab{noise}{Accuracy with corrupted support labels. Each selected label is replaced uniformly by a different answer. At $N=32$, the nominal rates 10\% and 20\% change three and six labels. At $N=128$ they change 13 and 26.}{6}{%
\begin{tabular}{@{}lrrrrrrrr@{}}
\toprule
Suite & $N$ & Noise & Prompt & Formula & Linear & Final & Key & Updater \\
\midrule
Public & 32 & 0\% & 70.3 & 74.5 & 76.2 & 77.1 & 77.8 & 74.9 \\
 &  & 10\% & 69.2 & 72.2 & 73.3 & 74.8 & 75.5 & 73.4 \\
 &  & 20\% & 69.0 & 70.5 & 69.9 & 72.3 & 71.6 & 72.7 \\
\addlinespace
Coded & 32 & 0\% & 63.3 & 68.6 & 70.4 & 71.5 & 72.2 & 70.8 \\
 &  & 10\% & 63.4 & 64.8 & 68.5 & 69.0 & 70.8 & 69.0 \\
 &  & 20\% & 60.4 & 63.9 & 65.3 & 66.1 & 67.3 & 65.2 \\
\addlinespace
Written & 128 & 0\% & 85.8 & 87.6 & 92.6 & 94.4 & 96.1 & 93.8 \\
 &  & 10\% & \na & 77.7 & 85.8 & 84.2 & 85.9 & 89.1 \\
 &  & 20\% & \na & 70.7 & 80.9 & 74.7 & 79.9 & 85.2 \\
\addlinespace
Generated & 128 & 0\% & 70.3 & 65.9 & 84.2 & 88.2 & 85.5 & 84.8 \\
 &  & 10\% & \na & 60.3 & 78.3 & 79.2 & 77.1 & 79.7 \\
 &  & 20\% & \na & 59.8 & 68.2 & 70.7 & 70.1 & 72.4 \\
\bottomrule
\end{tabular}%
}

\apptab{interaction}{Exploratory comparison in points. The gap is updater minus key classifier. We subtract the clean gap from the noisy gap within each task before resampling. A positive change indicates that the updater lost less accuracy.}{5}{%
\begin{tabular}{@{}lrrrr@{}}
\toprule
Suite & $N$ & Clean gap & Gap at 20\% & Change in gap \\
\midrule
Public & 32 & $-2.89\,[-5.48,\,-0.94]$ & $+1.09\,[-1.74,\,3.51]$ & $+3.98\,[1.98,\,5.90]$ \\
Coded & 32 & $-1.39\,[-3.18,\,0.23]$ & $-2.08\,[-4.28,\,-0.12]$ & $-0.69\,[-2.49,\,0.93]$ \\
Written & 128 & $-2.34\,[-4.43,\,-0.52]$ & $+5.21\,[2.60,\,7.94]$ & $+7.55\,[4.30,\,11.20]$ \\
Generated & 128 & $-0.78\,[-2.47,\,1.17]$ & $+2.34\,[0.78,\,3.91]$ & $+3.12\,[0.52,\,5.47]$ \\
\bottomrule
\end{tabular}%
}

\clearpage
\section{Training and Validation Checks}
\label{app:checks}

The starting network precedes the third training stage. The independent layer-20 and layer-16 networks each trained for three hours on an earlier task mix with histories of 16 to 1,024. The repeated final stage continues from the independent layer-20 run. These rows share three initializations.

\apptab{networks}{Public and coded task accuracy at \taskN{32}. Each gap compares the named system with the full prompt. The starting network's public interval has an endpoint near zero.}{6}{%
\begin{tabular}{@{}lrrrr@{}}
\toprule
Network & Public & Gap to prompt & Coded & Gap to prompt \\
\midrule
Final updater & 74.9 & $+4.7\;[0.8,\,8.7]$ & 70.8 & $+7.5\;[3.7,\,11.5]$ \\
Before the final stage & 74.6 & $+4.3\;[0.0,\,8.9]$ & 69.7 & $+6.4\;[2.0,\,11.1]$ \\
Independent layer 20 & 74.1 & $+3.9\;[0.2,\,7.9]$ & 70.1 & $+6.8\;[2.9,\,11.1]$ \\
Repeated final stage & 74.5 & $+4.2\;[0.2,\,8.4]$ & 71.2 & $+7.9\;[3.8,\,12.4]$ \\
Independent layer 16 & 68.8 & $-1.5\;[-5.2,\,2.4]$ & 69.4 & $+6.1\;[1.3,\,10.9]$ \\
\bottomrule
\end{tabular}%
}

\paragraph{Choosing the transform.}
We resample tasks within each validation group 5,000 times and average group means. Correlations between coded and original tasks may narrow these intervals. The setting $g=3$ performed close to the best candidate while leaving the ridge penalty unchanged. With the final network, using six steps instead of three gained $0.1$ points $[-1.1,1.3]$. We kept three.

\apptab{map_choice}{Validation scores with 32 examples and fixed strength. The multiplier scales the learned ridge penalty. Differences compare each system with its own untransformed counterpart.}{6}{%
\begin{tabular}{@{}lrrrr@{}}
\toprule
Network & $g$ & Ridge $\times$ & Validation & vs no map \\
\midrule
Starting network & -- & 1 & 64.4 & -- \\
Starting network & 0.3 & 1 & 65.2 & $+0.8\;[-0.5,\,2.0]$ \\
Starting network & 3 & 1 & 65.6 & $+1.2\;[0.0,\,2.4]$ \\
Starting network & 30 & 1 & 64.5 & $+0.1\;[-0.7,\,1.0]$ \\
Starting network & 0.3 & 0.1 & 65.8 & $+1.4\;[-0.1,\,2.8]$ \\
Starting network & 3 & 0.1 & 65.5 & $+1.1\;[-0.3,\,2.4]$ \\
Starting network & 0.3 & 10 & 60.5 & $-3.9\;[-6.0,\,-1.8]$ \\
Starting network & 3 & 10 & 62.2 & $-2.2\;[-4.0,\,-0.5]$ \\
\addlinespace
Final network & -- & 1 & 65.0 & -- \\
Final network & 3 & 1 & 66.7 & $+1.7\;[0.5,\,2.9]$ \\
\bottomrule
\end{tabular}%
}

\paragraph{Additional fitting.}
L-BFGS fits a correction to linearized support scores using cross-entropy and a $10^{-5}$ penalty after scaling. This differs from the query objective. The last row fits a score correction with penalty $10^{-4}$ and maps it back through the pseudoinverse of the mean centered Jacobian. Extra steps reuse the final trained scale.

\apptab{write_vs_solve}{Diagnostics on the starting network at \taskN{32}. The reference is the three-step update without the transform. The scores use the full model on validation queries.}{7}{%
\begin{tabular}{@{}lrr@{}}
\toprule
Variant & Validation & Difference \\
\midrule
\multicolumn{3}{@{}l}{\emph{Refinement and covariance transform}} \\
\quad Three steps & 64.4 & -- \\
\quad 6 steps & 64.3 & $-0.1\;[-1.6,\,1.4]$ \\
\quad 12 steps & 63.7 & $-0.7\;[-2.8,\,1.3]$ \\
\quad 24 steps & 61.9 & $-2.5\;[-4.9,\,-0.2]$ \\
\quad With the map & 65.6 & $+1.2\;[0.0,\,2.4]$ \\
\quad With the map, 6 steps & 66.3 & $+1.9\;[0.2,\,3.7]$ \\
\addlinespace
\multicolumn{3}{@{}l}{\emph{Linearized cross-entropy fits}} \\
\quad Correction to the update & 65.0 & $+0.6\;[-0.2,\,1.5]$ \\
\quad From zero, mean read separately & 60.9 & $-3.5\;[-6.6,\,-0.4]$ \\
\quad From zero, raw keys & 46.0 & $-18.4\;[-22.5,\,-14.5]$ \\
\quad Through the classifier's scores & 59.7 & $-4.7\;[-7.9,\,-1.7]$ \\
\bottomrule
\end{tabular}%
}
\clearpage
\section{Prompt Length and Computational Cost}
\label{app:costs}

The retrieval comparison keeps the 32 available examples fixed. Table~\ref{tab:selected} reports the size of the resulting prompt, which includes the new query. Table~\ref{tab:costs} instead counts only newly processed tokens after setup. Prompt length and the number of tokens processed for a query therefore answer different questions.

\apptab{selected}{Retrieval from 32 examples. Input tokens are means on public tasks. Dashes indicate that the measurement is omitted.}{9}{%
\begin{tabular}{@{}lrrr@{}}
\toprule
Examples shown & Public & Coded & Input tokens \\
\midrule
4 most similar & 68.6 & 61.3 & 514 \\
8 most similar & 69.6 & 61.7 & 791 \\
16 most similar & 69.5 & 63.3 & 1{,}351 \\
All 32 & 70.3 & 63.3 & -- \\
\bottomrule
\end{tabular}%
}

\paragraph{Warm-cache timing.}
The timing sample has six tasks from each listed suite and 64 queries per task. We use a T4 GPU, pretokenized inputs and one query at a time. Timing includes GPU synchronization. The prompt implementation reuses the prefix shared by the examples and instructions. The updater reads the task instructions together with each new query. The per-task storage column excludes the base model and shared network. It counts the prefix state or the full single-precision $2{,}560\times9{,}216$ matrix. It excludes transient memory during setup.

\apptab{costs}{Mean setup time, query latency, new tokens per query and per-task storage. Setup for the earlier updater combines measured feature time with the measured 32-example prediction and solve time. At $N=128$ the setup figure is therefore approximate.}{6}{%
\begin{tabular}{@{}lrlrrrr@{}}
\toprule
Suite & $N$ & Method & Setup (s) & Per case (ms) & Tokens & Stored (MB) \\
\midrule
Public & 32 & Cached prompt & 2.0 & 179 & 186 & 141 \\
 &  & Updater & 13.8 & 197 & 225 & 94 \\
\addlinespace
Coded & 32 & Cached prompt & 1.0 & 109 & 103 & 95 \\
 &  & Updater & 10.2 & 137 & 143 & 94 \\
\addlinespace
Written rules & 128 & Cached prompt & 4.2 & 124 & 101 & 227 \\
 &  & Updater & 45.4 & 143 & 142 & 94 \\
\bottomrule
\end{tabular}%
}

\paragraph{Comparing setup budgets.}
The LoRA time at 40 passes is the mean across the 53 public tasks. It includes 5.8 seconds preparing features and 196.5 seconds training the adapter. Shorter times extrapolate the training component linearly in the pass count. For each budget we show the best validation score available at that number of passes. Validation scores average the two groups defined in Section~\ref{sec:design}. The updater row pairs the final model's validation score with a setup estimate from the earlier timing study. It omits the transform cost and is not an end-to-end measurement of that checkpoint.

\apptab{lora_time}{Setup estimates at 32 examples on public tasks and corresponding validation accuracy (\%). The two columns use different task sets.}{10}{%
\begin{tabular}{@{}lrr@{}}
\toprule
Method & Setup (s) & Validation \\
\midrule
Updater & 14 & 66.7 \\
LoRA, 5 passes & 30 & 52.1 \\
LoRA, 10 passes & 55 & 56.4 \\
LoRA, 20 passes & 104 & 60.9 \\
LoRA, 40 passes & 202 & 67.8 \\
\bottomrule
\end{tabular}%
}

\paragraph{What the timings omit.}
The updater's per-task deployment cost excludes cross-task training and fitting the shared transform. The stored matrix has a fixed size, but computing all support derivatives and factoring the Gram matrix become more expensive as $N$ grows. A dense Cholesky factorization takes $O(N^3)$ time and $O(N^2)$ storage. Timing the final updater against both linear classifiers under a common protocol would be necessary for a full cost comparison.

\clearpage
\section{Private Evaluation}
\label{app:private}

\subsection{The two tests with a global strength}

Window A is the newest and B immediately precedes it. Each task and window has the same 400 test cases at all five history sizes. \emph{Mode} predicts the most common support label. \emph{Words} is logistic regression on TF-IDF word unigrams and bigrams. \emph{Linear} adds a classifier on untransformed final states to the model scores. \emph{Form.} and \emph{Update} both use strength 1. \emph{Auto} selects the updater strength on a split of the support set as described in Appendix~\ref{app:controls}. Prompting was evaluated at 32, 128 and 1,000 examples. Dashes denote unmeasured settings.

\apptab{window1}{Window A. Accuracy (\%) for each task and history size. The validation-selected strength was fixed before evaluating the window.}{5.5}{%
\begin{tabular}{@{}lrrrrrrrrr@{}}
\toprule
Task & $N$ & Base & Mode & Words & Prompt & Form. & Linear & Update & Auto \\
\midrule
Expense & 8 & 77.5 & 28.0 & 41.8 & \na & 82.5 & 89.0 & 65.5 & 65.5 \\
 & 32 & 77.5 & 28.0 & 58.2 & 87.0 & 72.2 & 71.5 & 59.0 & 86.8 \\
 & 128 & 77.5 & 28.0 & 88.0 & 94.5 & 89.5 & 90.0 & 58.8 & 58.8 \\
 & 512 & 77.5 & 28.0 & 90.5 & \na & 90.8 & 90.5 & 62.7 & 89.8 \\
 & 1{,}000 & 77.5 & 28.0 & 93.0 & 97.0 & 94.0 & 95.2 & 65.2 & 91.8 \\
\addlinespace
Agent & 8 & 57.0 & 57.0 & 57.0 & \na & 56.8 & 56.0 & 57.0 & 57.0 \\
 & 32 & 57.0 & 57.0 & 57.0 & 56.8 & 53.8 & 50.5 & 57.5 & 59.0 \\
 & 128 & 57.0 & 57.0 & 59.0 & 60.2 & 52.8 & 59.0 & 59.0 & 59.0 \\
 & 512 & 57.0 & 57.0 & 57.0 & \na & 55.2 & 57.8 & 56.0 & 54.0 \\
 & 1{,}000 & 57.0 & 57.0 & 61.5 & 63.0 & 52.8 & 56.0 & 56.8 & 56.8 \\
\addlinespace
Unit & 8 & 76.5 & 77.5 & 77.5 & \na & 77.5 & 77.5 & 77.5 & 77.5 \\
 & 32 & 76.5 & 77.5 & 77.5 & 77.2 & 77.5 & 76.8 & 77.2 & 77.2 \\
 & 128 & 76.5 & 77.5 & 77.5 & 77.0 & 77.8 & 76.0 & 77.0 & 77.0 \\
 & 512 & 76.5 & 77.5 & 78.0 & \na & 77.5 & 76.0 & 76.5 & 76.5 \\
 & 1{,}000 & 76.5 & 77.5 & 77.8 & 77.0 & 77.8 & 78.2 & 78.0 & 78.0 \\
\bottomrule
\end{tabular}%
}

The second test used the smallest candidate whose paired validation interval against the best contained zero. The best score was 66.72\% at strength 1. Strength 0.4 scored 64.89\%, a difference of $-1.83$ points $[-3.43,-0.37]$. All smaller candidates also failed this test. Strength 2 scored 66.60\%. The rule therefore chose 1.

\apptab{window2}{Window B. Accuracy (\%) on disjoint earlier records. The last column compares the selected update with the base model in points. Intervals come from 10,000 paired resamples of test cases with seed 2026.}{3.4}{%
\begin{tabular}{@{}lrrrrrrrrrr@{}}
\toprule
Task & $N$ & Base & Mode & Words & Prompt & Form. & Linear & Update & Auto & Update $-$ base \\
\midrule
Expense & 8 & 82.8 & 16.2 & 22.8 & \na & 59.5 & 25.0 & 70.2 & 70.2 & $-12.5\;[-16.5,\,-8.5]$ \\
 & 32 & 82.8 & 16.2 & 22.8 & 41.0 & 57.5 & 24.2 & 33.2 & 11.5 & $-49.5\;[-55.0,\,-44.0]$ \\
 & 128 & 82.8 & 16.2 & 39.5 & 77.8 & 42.8 & 39.8 & 34.8 & 77.8 & $-48.0\;[-53.5,\,-42.5]$ \\
 & 512 & 82.8 & 16.2 & 53.0 & \na & 65.0 & 77.5 & 31.5 & 83.8 & $-51.2\;[-56.5,\,-46.0]$ \\
 & 1{,}000 & 82.8 & 2.8 & 66.0 & 80.8 & 57.2 & 77.2 & 29.8 & 37.0 & $-53.0\;[-58.5,\,-47.5]$ \\
\addlinespace
Agent & 8 & 50.7 & 50.7 & 53.0 & \na & 49.8 & 47.0 & 44.5 & 44.5 & $-6.2\;[-13.2,\,0.8]$ \\
 & 32 & 50.7 & 50.7 & 48.5 & 49.8 & 49.2 & 49.2 & 51.5 & 53.8 & $+0.8\;[-4.8,\,6.0]$ \\
 & 128 & 50.7 & 50.7 & 53.5 & 58.2 & 52.5 & 50.2 & 53.8 & 53.8 & $+3.0\;[-3.0,\,9.0]$ \\
 & 512 & 50.7 & 50.7 & 57.0 & \na & 54.2 & 52.8 & 55.8 & 55.8 & $+5.0\;[-0.8,\,10.8]$ \\
 & 1{,}000 & 50.7 & 50.7 & 59.8 & 58.0 & 54.2 & 59.5 & 53.0 & 53.8 & $+2.2\;[-4.0,\,8.5]$ \\
\addlinespace
Unit & 8 & 68.0 & 21.8 & 51.5 & \na & 43.5 & 33.8 & 31.2 & 58.0 & $-36.8\;[-44.2,\,-29.2]$ \\
 & 32 & 68.0 & 69.8 & 70.0 & 59.8 & 58.0 & 63.2 & 59.8 & 59.8 & $-8.2\;[-12.8,\,-3.8]$ \\
 & 128 & 68.0 & 69.8 & 71.0 & 66.2 & 69.0 & 70.5 & 70.0 & 70.0 & $+2.0\;[-1.2,\,5.5]$ \\
 & 512 & 68.0 & 69.8 & 74.0 & \na & 63.5 & 73.8 & 72.8 & 72.8 & $+4.8\;[1.2,\,8.2]$ \\
 & 1{,}000 & 68.0 & 69.8 & 69.8 & 69.2 & 74.0 & 72.8 & 74.2 & 74.2 & $+6.2\;[3.0,\,9.8]$ \\
\bottomrule
\end{tabular}%
}

For unit assignment in B, the default update loses 36.8 points with eight examples and gains 6.2 with 1,000. The same queries recur across history sizes. Each comparison therefore depends on the others.

\clearpage
\subsection{How the strength affects expense assignment}

We report the full sweep because a single chosen strength can obscure instability. We evaluated each strength throughout the three refinement steps. The results describe the behavior of each setting on already examined test data. Choosing the best column for each row would require the test answers.

\apptab{sweep}{Expense accuracy (\%) at each strength. The base model scored 77.5\% in A and 82.75\% in B. The last column gives the strength chosen using the support split alone.}{8}{%
\begin{tabular}{@{}lrrrrrrr@{}}
\toprule
Window & $N$ & 0.05 & 0.15 & 0.4 & 1 & 2 & Auto choice \\
\midrule
A & 8 & 79.8 & 82.5 & 86.8 & 65.5 & 57.5 & 1 \\
 & 32 & 80.5 & 83.8 & 86.8 & 59.0 & 57.5 & 0.4 \\
 & 128 & 80.8 & 85.2 & 89.0 & 58.8 & 57.8 & 1 \\
 & 512 & 81.8 & 89.2 & 89.8 & 62.7 & 58.5 & 0.4 \\
 & 1{,}000 & 81.5 & 88.0 & 91.8 & 65.2 & 58.8 & 0.4 \\
\addlinespace
B & 8 & 87.2 & 89.0 & 85.2 & 70.2 & 17.5 & 1 \\
 & 32 & 85.2 & 86.8 & 80.0 & 33.2 & 11.5 & 2 \\
 & 128 & 85.5 & 86.5 & 77.8 & 34.8 & 22.2 & 0.4 \\
 & 512 & 85.2 & 83.8 & 47.5 & 31.5 & 29.2 & 0.15 \\
 & 1{,}000 & 84.8 & 85.0 & 37.0 & 29.8 & 23.2 & 0.4 \\
\bottomrule
\end{tabular}%
}

\subsection{The third test and its decision rule}
\label{app:third}

We fixed the following procedure before scoring the next older support windows. Only the agent and unit tasks have a third window. The expense results reuse windows A and B and are excluded from every formal criterion.

\paragraph{Histories of 8 or 32 examples.}
We split validation tasks into groups with meaningful and coded answer names. For each group and history size, we maximize the worst task-specific accuracy change from the base model, breaking ties by higher mean accuracy and then smaller strength. This selects 0.4 for both support tasks at either size. For the retrospective expense comparison it selects 0.05 at eight examples and 0.15 at 32.

\paragraph{Histories of 128, 512 or 1,000 examples.}
Let $S_f$ contain the oldest $N-64$ support decisions and $S_c$ the newest 64. For each candidate strength, build an update from $S_f$ and count correct predictions on $S_c$. Choose the highest count, breaking ties by smaller strength. On $S_c$ resample the paired differences of correctness indicators 2,000 times with seed $2026+N$. Use the chosen update only when the lower endpoint of its percentile 95\% interval exceeds zero. Otherwise return the base model. An enabled update uses the same $N-64$ cases as the screened candidate, with no refitting.

\paragraph{Criteria.}
For each combination of task and history size, the upper endpoint of the paired 95\% interval must be nonnegative. All ten lower endpoints must also exceed $-3.125$ points, a tolerance set from validation. Finally, the one-sided 95\% lower confidence bound on the mean gain over all ten comparisons must exceed zero. For the mean, each of 10,000 bootstrap replicates resamples 400 test indices per task and applies the same indices at every history size for that task. The procedure uses seed 2026. These intervals condition on the realized support histories and ignore temporal dependence between test cases.

\paragraph{Interpreting abstention.}
Withholding an update yields exactly the base model's predictions and hence a zero-width interval for the paired difference. Five of the six fresh long-history comparisons have this property. Counting them as successful adaptations would overstate what the rule achieved.

\clearpage
\subsection{Third-window results and retrospective checks}

Only the first ten rows of Table~\ref{tab:window3} test the prespecified criteria.

\apptab{window3}{Accuracy (\%) under the third decision rule. Strength 1 uses all $N$ examples. Rule shows accuracy after selection. Asterisks mark retrospective comparisons.}{4.9}{%
\begin{tabular}{@{}lrrrrrrrr@{}}
\toprule
Task & $N$ & Base & Prompt & Linear & $\alpha=1$ & Rule & $\alpha$ & Rule $-$ base \\
\midrule
Agent & 8 & 47.2 & \na & 44.2 & 45.2 & 45.0 & 0.4 & $-2.2\;[-6.5,\,2.0]$ \\
 & 32 & 47.2 & 53.2 & 48.8 & 47.2 & 45.5 & 0.4 & $-1.8\;[-8.0,\,4.8]$ \\
 & 128 & 47.2 & 55.8 & 48.5 & 52.0 & 47.2 & off & $+0.0\;[0.0,\,0.0]$ \\
 & 512 & 47.2 & \na & 52.8 & 55.5 & 47.2 & off & $+0.0\;[0.0,\,0.0]$ \\
 & 1{,}000 & 47.2 & 58.2 & 55.2 & 54.8 & 52.0 & 0.15 & $+4.8\;[-1.2,\,10.8]$ \\
\addlinespace
Unit & 8 & 86.2 & \na & 77.8 & 75.0 & 67.8 & 0.4 & $-18.5\;[-23.0,\,-14.0]$ \\
 & 32 & 86.2 & 86.8 & 85.8 & 84.2 & 83.5 & 0.4 & $-2.8\;[-6.0,\,0.2]$ \\
 & 128 & 86.2 & 85.8 & 85.0 & 85.8 & 86.2 & off & $+0.0\;[0.0,\,0.0]$ \\
 & 512 & 86.2 & \na & 85.5 & 86.8 & 86.2 & off & $+0.0\;[0.0,\,0.0]$ \\
 & 1{,}000 & 86.2 & 86.8 & 84.8 & 86.0 & 86.2 & off & $+0.0\;[0.0,\,0.0]$ \\
\addlinespace
Expense A$^*$ & 8 & 77.5 & \na & 89.0 & 65.5 & 79.8 & 0.05 & $+2.2\;[0.5,\,4.2]$ \\
 & 32 & 77.5 & \na & 72.0 & 59.0 & 83.8 & 0.15 & $+6.2\;[3.5,\,9.2]$ \\
 & 128 & 77.5 & \na & 90.0 & 58.8 & 77.5 & off & $+0.0\;[0.0,\,0.0]$ \\
 & 512 & 77.5 & \na & 90.5 & 61.5 & 90.0 & 0.15 & $+12.5\;[9.0,\,16.2]$ \\
 & 1{,}000 & 77.5 & \na & 95.2 & 65.5 & 92.2 & 0.4 & $+14.8\;[11.2,\,18.5]$ \\
\addlinespace
Expense B$^*$ & 8 & 82.8 & \na & 25.0 & 70.2 & 87.2 & 0.05 & $+4.5\;[2.5,\,6.8]$ \\
 & 32 & 82.8 & \na & 24.2 & 33.2 & 86.8 & 0.15 & $+4.0\;[1.8,\,6.5]$ \\
 & 128 & 82.8 & \na & 39.8 & 34.8 & 86.5 & 0.4 & $+3.8\;[0.5,\,7.0]$ \\
 & 512 & 82.8 & \na & 77.5 & 31.5 & 31.5 & 1 & $-51.2\;[-56.5,\,-45.8]$ \\
 & 1{,}000 & 82.8 & \na & 77.2 & 29.8 & 42.5 & 1 & $-40.2\;[-45.5,\,-35.0]$ \\
\bottomrule
\end{tabular}%
}

\apptab{grid3}{Accuracy (\%) of the most common label and each full-history update. Asterisks mark retrospective comparisons.}{7.2}{%
\begin{tabular}{@{}lrrrrrrr@{}}
\toprule
Task & $N$ & Mode & 0.05 & 0.15 & 0.4 & 1 & 2 \\
\midrule
Agent & 8 & 47.2 & 47.2 & 46.8 & 45.0 & 45.2 & 46.5 \\
 & 32 & 47.2 & 47.8 & 49.0 & 45.5 & 47.2 & 50.0 \\
 & 128 & 47.2 & 48.2 & 54.2 & 52.5 & 52.0 & 52.5 \\
 & 512 & 47.2 & 52.5 & 53.5 & 53.8 & 55.5 & 55.8 \\
 & 1{,}000 & 47.2 & 56.2 & 50.2 & 53.2 & 54.8 & 56.2 \\
\addlinespace
Unit & 8 & 86.8 & 86.0 & 81.0 & 67.8 & 75.0 & 82.0 \\
 & 32 & 86.8 & 86.8 & 86.0 & 83.5 & 84.2 & 87.0 \\
 & 128 & 86.8 & 86.5 & 84.2 & 81.0 & 85.8 & 85.8 \\
 & 512 & 86.8 & 85.5 & 78.0 & 83.2 & 86.8 & 87.0 \\
 & 1{,}000 & 86.8 & 86.0 & 85.0 & 85.8 & 86.0 & 86.2 \\
\addlinespace
Expense A$^*$ & 8 & 28.0 & 79.8 & 82.5 & 86.8 & 65.5 & 57.5 \\
 & 32 & 28.0 & 80.5 & 83.8 & 86.5 & 59.0 & 57.5 \\
 & 128 & 28.0 & 81.0 & 85.2 & 88.5 & 58.8 & 57.8 \\
 & 512 & 28.0 & 81.8 & 89.8 & 90.0 & 61.5 & 58.5 \\
 & 1{,}000 & 28.0 & 81.5 & 88.0 & 91.8 & 65.5 & 58.8 \\
\addlinespace
Expense B$^*$ & 8 & 16.2 & 87.2 & 89.0 & 85.2 & 70.2 & 17.5 \\
 & 32 & 16.2 & 85.2 & 86.8 & 80.0 & 33.2 & 11.5 \\
 & 128 & 16.2 & 85.5 & 86.5 & 77.8 & 34.8 & 22.2 \\
 & 512 & 16.2 & 85.2 & 83.8 & 47.5 & 31.5 & 29.2 \\
 & 1{,}000 & 2.8 & 84.8 & 85.0 & 37.0 & 29.8 & 23.2 \\
\bottomrule
\end{tabular}%
}

Full-history reruns vary slightly in A, e.g., 61.5\% versus 62.7\% with 512 examples at strength 1. The rule fits on $N-64$ examples for $N\ge128$, so it can exceed the best full-history score.
\end{document}